\documentclass[sn-mathphys-num]{sn-jnl}
\usepackage{graphicx} 
\usepackage[english]{babel}
\usepackage{booktabs}
\usepackage{siunitx} 
\usepackage{tikz}
\usepackage{amsthm,amssymb}
\usepackage{amsmath}
\usepackage{array}

\usepackage{subcaption}

\title{A fast multicriteria model for 3D crack image generation}

\author*[1]{\fnm{Martin Alexander} \sur{Memmesheimer}}\email{martin.memmesheimer@rptu.de}
\equalcont{These authors contributed equally to this work.}
\author[1]{\fnm{Andrei} \sur{Rotaru}}\email{rotaru@rptu.de}
\equalcont{These authors contributed equally to this work.}
\author*[1]{\fnm{Christian} \sur{Jung}}\email{christian.jung@rptu.de}
\author[1]{\fnm{Sven O.} \sur{Krumke}}\email{krumke@rptu.de}
\author*[1]{\fnm{Claudia} \sur{Redenbach}}\email{claudia.redenbach@rptu.de}
\author[2]{\fnm{Katja} \sur{Schladitz}}\email{katja.schladitz@itwm.fraunhofer.de}

\affil[1]{\orgdiv{Department of Mathematics}, \orgname{RPTU University Kaiserslautern-Landau}, \orgaddress{Gottlieb-Daimler Str.\ 48, 67663 Kaiserslautern, Germany}}
\affil[2]{\orgname{Fraunhofer Institute for Industrial Mathematics ITWM}, \orgaddress{Fraunhofer Platz 1, 67663 Kaiserslautern, Germany}}

\hypersetup{pdftitle={A fast multicriteria model for 3D crack image generation},
            pdfsubject={},
            pdfauthor={Martin~Alexander~Memmesheimer, Andrei~Rotaru, Christian~Jung, Sven~O.~Krumke, Claudia~Redenbach, Katja~Schladitz},
            pdfkeywords={Computed tomography, Fracture modeling, Voronoi diagram, Tessellations, Multicriteria network optimization, Data synthesis}
}

\abstract{
Automated segmentation of cracks in images can assist in the inspection of roads and buildings and help understand failure mechanisms of concrete. Manual pixel-wise annotation of cracks is error-prone and impractical, especially in 3D images as generated by computed tomography. Semi-synthetic data obtained by superimposing synthetic crack structures on real-world background images have been shown to be a promising alternative. 
These semi-synthetic images come along with the discretized crack as ground truth and maintain a very high degree of realism thanks to the real backgrounds used. Here, we propose a significant speed-up of the crack simulation algorithm that allows for an efficient computation of both the single and multicriteria minimum-weight surface problem. In addition, we show how the crack structures can be adapted to the background image by incorporating the voxel gray values into the optimization problem.
This unleashes the full potential of generating the cracks based on a parametric stochastic geometry model and opens up new possibilities for adapting training data to new applications.  
}

\keywords{Computed tomography, Fracture modeling, Voronoi diagram, Tessellations, Multicriteria network optimization, Data synthesis}

\begin{document}

\maketitle

\section{Introduction}
\label{sec:introduction}
Cracks in materials are abundant. Analyzing cracks based on 2D or 3D image 
data ensures quality, prevents damage, yields deeper insight into material 
models, and thus helps to improve products and buildings while saving on 
resources and CO$_2$ emissions at the same time.
Civil engineers have studied concrete parts under load to gain a better understanding of this ubiquitous material for decades. Usually, they observe cracks and their development on the sample surface, only. Recently, non-destructive 3D imaging of concrete has gained more and more interest \cite{Alhusain21, Brisard20, duPlessis19, Dybel22, schnell10, hauch-maryamh2022, herrmann2013, dresden-buildings23a, dresden-buildings23b, concrete-insitu-li2023, golewski-cracks-review2023}. 
A prerequisite for making full use of this imaging technique is however to reliably segment the crack structure in the 3D image. That is, all voxels in the reconstructed tomographic image belonging to the crack should be correctly identified. This so-called semantic segmentation is an inevitable prerequisite for any quantitative analysis.
However, it is a challenging task as cracks  are thin, their shapes can vary widely, and they are hard to separate from the image background.

In general, machine learning (ML) models, in particular deep learning  models based on image convolutions (convolutional neural networks, CNN) can solve semantic segmentation tasks very well. 
The problem with deep learning for 3D crack segmentation is however the lack of annotated training data as humans are not very confident in marking crack 
pixels in 2D images and even less in 3D.

Synthetic crack structures superimposed on computed tomography (CT) images of real concrete can fill this gap. 
Moreover, the resulting semi-synthetic training data come along with a consistent ground truth and can in principle be generated in the required amounts.  Minimum-weight surfaces in 3D Voronoi diagrams are versatile, can branch and be adapted to the observed roughness and local thickness, while being controlled by very few parameters \cite{jung22cracks}.  Semi-synthetic image data generated this way have been used successfully to quantitatively compare segmentation methods \cite{barisin22} and to train machine learning models for crack segmentation \cite{barisin22, barisin22riesz, itwm-ml-book, cmds-proceedings, nowacka24, ict24}.  A dataset has been published as well~\cite{vorocrack3d}.

However, large-scale usage of these synthetic cracks and their embedding into a workflow for civil engineers has so far been 
hampered by the computational effort for their generation. In addition, crack simulation was not viewed in a multicriteria setting and, hence, also independent of the image content, although~\cite{Jung2025} proposed image-adaptive facet weights.  This way, realistic scenarios such as cracks growing along the boundary of inclusions cannot be guaranteed.

Here, we suggest a new algorithm for the crack surface generation based on minimum graph cuts
\cite{kirsanov2004minimal}, which significantly reduces the computational effort for the simulation of crack structures. The achieved speed-up extends the amount and range of crack structures that can be studied in practice and enables the solution of multicriteria optimization problems. In addition, we show how image adaptive weights can be used to further control the crack position. 

\section{Real crack structures}\label{sec:Real Cracks}

Several datasets for crack detection and segmentation in 2D have been published. They contain digital images of concrete or pavement surfaces taken by a conventional camera. Images can contain distortions due to perspective as well as environmental effects such as shadows or occlusion of the cracks by other objects. 

Datasets for crack detection, i.e., labeling of complete images as ``contains a crack'' or ``does not contain a crack'', include SDNET2018 \cite{SDNET} for concrete bridge decks, walls, and pavements and \"Ozgenel's ``Concrete Crack Images for Classification'' \cite{Ozgenel}. 

Pixel-wise annotation for 2D images is for example provided by the DeepCrack dataset \cite{liu2019deepcrack} consisting of RGB images of pavement structures with and without cracks. DeepCrack contains 300 RGB images and associated manual annotation maps for training and another 237 RGB images and corresponding annotated maps for testing. 

Another such dataset is CRACK500 \cite{zhang2016road, yang2019feature}. This benchmark dataset contains 500 2D images of pavement surfaces with cracks. It covers diverse environmental conditions, surface textures, and crack patterns. Each image is manually annotated with pixel-level segmentation masks for crack regions.

The CrackForest \cite{shi2016automatic, cui2015pavement} dataset is a labeled collection of images representing road cracks, offering insights into the typical conditions of urban road surfaces. It consists of 118 RGB images of size $480 \times 320$ pixels.

\begin{figure}[t]
	\centering
    \includegraphics[width=\columnwidth]{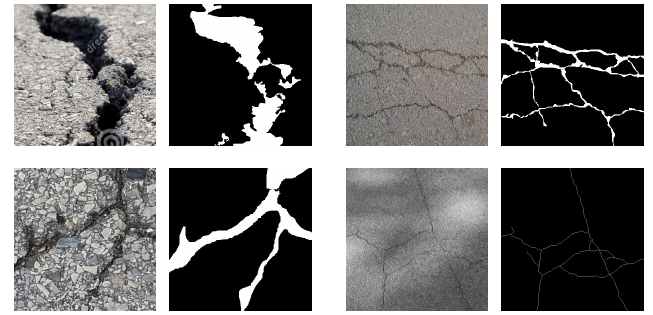}
	\caption{Example images from the datasets mentioned in Section \ref{sec:Real Cracks}. Top row, left: DeepCrack. Top row, right: CrackForest. Bottom row, left: CRACK500. Bottom row, right: CrackTree200.}\label{fig:real-cracks-other}
\end{figure}

The CrackTree200 \cite{zou2012cracktree} dataset is a set of 206 pavement images of size $800 \times 600$ pixels with various kinds of cracks. Many of the images include effects such as shadows, occlusions, low contrast, and noise.
Example images are shown in Figure~\ref{fig:real-cracks-other}. 

\begin{figure}[ht]
	\centering
    \includegraphics[width=\columnwidth]{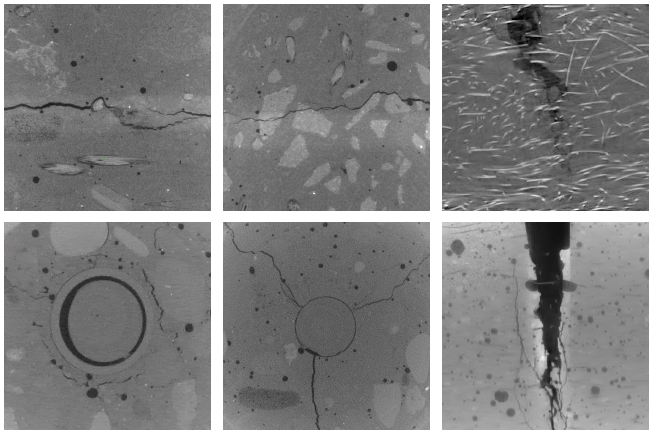}
	\caption{2D slices from sub-volumes of 3D CT images of various concrete types with cracks. Top row, from left to right: normal and high performance concrete, steel fiber reinforced concrete. Bottom row, from left to right: two examples of cracks initiated by a pull-out test as described in \cite{pullout-test-paper}, polymer fiber reinforced concrete after bending test. See \cite{nowacka24} for details on the fiber reinforced samples and their imaging conditions.}\label{fig:real-cracks-ours}
\end{figure}

We are not aware of any annotated real 3D dataset. However, Figure~\ref{fig:real-cracks-ours} gives an overview of the variation of crack shapes and sizes as well as the surrounding concrete structures including reinforcing bars and fibers.

\section{Semi-synthetic images of 3D cracks}
\label{sec:semi-synthetic}

In Section~\ref{sec:voronoi-cracks}, we derive crack structures as minimum-weight surfaces of random Voronoi diagrams. 
The subsequent Section~\ref{sec:Optimization} replaces the original naive linear programming approach for finding the minimum-weight surfaces by a minimum $s$-$t$ graph cut \cite{kirsanov2004minimal}. 
This essential new element reduces the computational effort to an extent that allows practical use of the whole workflow as sketched in Section~\ref{sec:usefulness-semi-synthetic}.

\subsection{Synthetic data generation pipeline}
\label{sec:voronoi-cracks}
Cracks are simulated as minimum-weight surfaces supported on the facet systems of random Voronoi diagrams as described in \cite{jung22cracks}. In the following, we briefly summarize the procedure. For details we refer to the original publication. 

\begin{figure}[htp]
	\centering
    \includegraphics[width=\columnwidth]{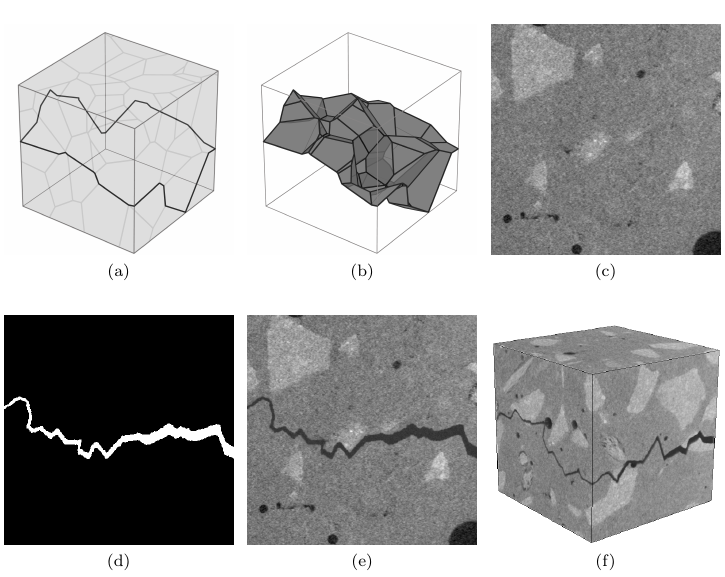}
    \caption{Crack model generation. Poisson-Voronoi diagram bounded by a cube and cycle on the boundary of the Voronoi diagram (a), minimum-weight surface (b), un-cracked section of a 3D CT image of concrete (c), binary image of the crack (d), planar section (e) and 3D rendering (f) of the synthetic crack structure embedded in the concrete background.}\label{fig:Voronoimodel}
\end{figure}

The procedure for generating the minimum-weight surface consists of the following steps, see also Figure~\ref{fig:Voronoimodel}.
\begin{enumerate}
	\item Generate a finite random point pattern $R$ as a realization of some point process model in the bounding cuboid $Q=[0,d_1]\times[0,d_2]\times[0,d_3]\subset\mathbb{R}^3$.
	\item Compute the Voronoi diagram generated by $R$, bounded by $Q$.
	\item Define functions $c,w$ assigning a non-negative weight to each of the edges and facets of the diagram, respectively.
	\item Choose a vertex on each of the four vertical edges of $Q$. Denote them by $u_1,u_2,u_3,u_4$. 
	Compute shortest paths from $u_1$ to $u_2$, $u_2$ to $u_3$, $u_3$ to $u_4$ and $u_4$ to $u_1$, via Dijkstra's algorithm, only using Voronoi edges that lie on the boundary of $Q$. The union of the four resulting paths $P$ is a cycle on the boundary of $Q$. 
	\item Compute a minimum-weight surface $S$ on the facet system of the diagram bounded by $P$ as described in Section \ref{sec:Optimization}.
	 \item
	 Discretize the minimum-weight surface $S$ into a binary image. This results in a piecewise planar surface with a constant thickness of 1 voxel.
	 \item
	 Apply a morphological dilation to obtain the desired crack width. Adaptive dilation allows generating cracks with locally varying thickness.
	 \item
	 To model the surface roughness of cracks, compute a Poisson-Voronoi diagram with a higher intensity than the one used for the minimum-weight surface. Every cell of this diagram that intersects the dilated crack is then discretized with voxel value 1.
	 \item
	 Apply a median filter to the resulting image and embed the discretized structure into a CT image of concrete. The gray value distribution inside the crack is set equal to the gray value distribution observed in air pores of the background CT image. 
  \item 
  Finally, the crack edges are "softened" by smoothing with a Gaussian filter applied to a region around the crack to mimic the partial volume effect.
	 \end{enumerate}

\subsection{Minimum-weight surface computation}
\label{sec:Optimization}

Sullivan~\cite{sullivan1990MinSurfaces} and Grady~\cite{Grady2010MinSurfaces} generated minimum-weight surfaces on a cellular complex by an extension of shortest paths to the $3$D case. Jung and Redenbach~\cite{jung22cracks} used this formulation to generate synthetic cracks in concrete as minimum-weight surfaces in Voronoi diagrams. 

To introduce the concept, let $K$ be a finite collection of polyhedral cells and $X_p(K)$ denote the set of $p$-dimensional faces within~$K$ for $p \in \{0,1,2,3\}$. That is, the cells are given by $X_3(K)$ and $X_0(K)$ represents their vertices, $X_1(K)$ their edges, and $X_2(K)$ their facets. In the following, the elements of $X_p(K)$ will be called $p$-cells. Both Voronoi diagrams and their duals meet the following requirements:
	\begin{enumerate}
		\item For every $p \in \{1,2,3\}$ the boundary of each $p$-cell $\tau_{p}$ is the union of lower dimensional faces. 
		\item The intersection $\tau_{q} = \tau^{1}_{p} \cap \tau^{2}_{p}$ of any two cells $\tau^{1}_{p}, \tau^{2}_{p} \in X_{p}(K)$ of $K$ is either empty or is a face of both cells such that $\tau_{q} \in X_{q}(K)$ for some $q \in \{0,\cdots, p\}$. In stochastic geometry, a tessellation with this property is called face-to-face.
	\end{enumerate}
The above means that the Voronoi diagram is a $3$-dimensional finite cell complex.

Given a closed cycle $P \subset X_1(K)$, a surface is defined by indicator variables $y_i \in \{0,1\}$ for the facets $f_i \in X_2(K)$. A surface is feasible if its boundary is $P$. To define the boundary properly, we assign arbitrary directions to every edge $e_j \in X_1(K)$ and consider every facet $f_i \in X_2(K)$ twice, once with edges arranged in clockwise and once in counterclockwise direction. The orientation of $P$ needs to be fixed either in clock- or counterclockwise direction. The edge $e_j$ and facet $f_i$ are called coherent if they are incident and the orientations of $e_j$ and its counterpart in $f_i$ coincide. If they are incident but the orientation does not coincide, they are called anti-coherent. The edge-facet incidence matrix is then defined by
\begin{equation}
    D_{ji} = \left\{ \begin{array}{cl} 
        1, & \text{if } e_j \text{ and } f_i \text{ are incident and coherent} \\
        -1, & \text{if } e_j \text{ and } f_i \text{ are incident and anti-coherent} \\
        0, & \text{otherwise}. \\
    \end{array} \right.
\end{equation}
The matrix vector product $Dy$ defines an oriented boundary of the surface. For the surface to be feasible, this boundary must equal $P$, i.e.\ $Dy=q$ with
\begin{equation}
    q_j = \left\{ \begin{array}{cl} 
        1, & \text{if } e_j \text{ is part of } P \text{ and coherent to it} \\
        -1, & \text{if } e_j \text{ is part of } P \text{ and anti-coherent to it} \\
        0, & \text{otherwise}. \\
    \end{array} \right.
\end{equation}
Given a weight function $w \colon X_2(K) \rightarrow \mathbb{R}_{>0}$, the minimum-weight surface is defined by
\begin{subequations}\label{Eq. Definition Min Surface LP}
\begin{alignat}{3}
    \min & \text{ } \sum_{i\colon f_i \in X_2(K)} w(f_i)y_i, & \\
    \text{subject to: }  & Dy=q & \\
    & y_i \in \{0,1\}.
\end{alignat}
\end{subequations}

Following the idea of Kirsanov~\cite{kirsanov2004minimal}, we transform the minimum-weight surface problem into a minimum $s$-$t$ cut problem on the Delaunay triangulation dual to the Voronoi diagram.

Let $K$ be a Voronoi diagram simulated in a cuboid $Q$ and let $P$ be a closed cycle on the boundary of $Q$. We now construct an undirected graph $G_K = (V_K, E_K)$ together with a capacity function $u\colon E_{K} \rightarrow \mathbb{R}_{\geq 0}\cup\{\infty\}$. 

$p$-cells that are located on the boundary of $Q$ are called exterior $p$-cells. An important observation for the construction is that the closed cycle $P$ divides the collection of exterior facets ($2$-cells) of the diagram into two sets. We denote by $U$ and $L$ the sets of exterior facets located above and below $P$, respectively.

\begin{figure}[t]
    \centering
    \includegraphics[width=\columnwidth]{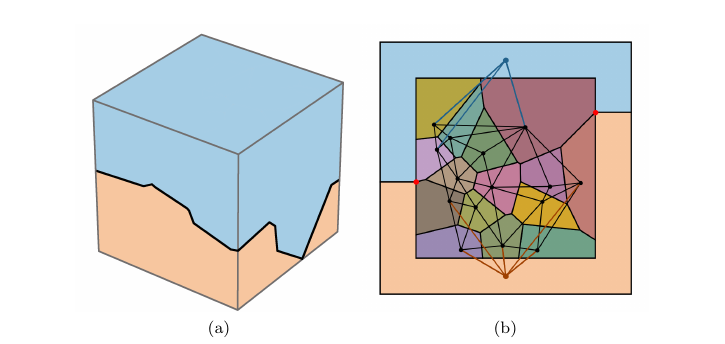}
    \caption{Illustration of the construction of the dual graph $G_K$. (a) $3$D visualization of the two outer cells $c_u$ (blue), $c_\ell$ (orange) added in Step~\ref{Enumerate: Enclosing cells} of the graph construction. (b) For clarity, we visualize Step~\ref{Enumerate: Graph construction} of the graph construction in a $2$D Voronoi diagram. In $2$D, the contour reduces to two points (red) and the graph contains an edge for each pair of neighboring cells. There are three types of edges: edges inside the Voronoi diagram (black), edges incident to $v_u$ (blue), and edges incident to $v_\ell$ (orange). Black edges get the capacity from the corresponding facet, while blue and orange edges have infinite capacity.}
\label{fig:Dual}
\end{figure}

The graph $G_{K} = (V_{K},E_{K})$ together with the capacity function $u$ is constructed as follows:
\begin{enumerate}
	\item Identify a node $v(c) \in V_{K}$ for each $3$-cell $c \in X_{3}(K)$. A natural choice is to use the generator of $c$ in the Voronoi diagram.
    \item \label{Enumerate: Enclosing cells} Extend the diagram by two non-planar 2-cells $f_{u}, f_\ell$ outside $Q$ that have boundary $P$ and enclose $U$ and $L$, respectively. Subsequently, attach two additional 3-cells $c_{u}$ and $c_\ell$ enclosed by $U \cup \{f_{u}\}$ and $L \cup \{f_\ell\}$, respectively. Add two corresponding nodes $v_{u}$, $v_\ell$ to $G_{K}$ which will represent the sink and the source node of the graph, respectively.
	\item \label{Enumerate: Graph construction} For each pair of neighboring $3$-cells, $c_{1}$,$c_{2}$, in $K$ extended by $c_u$ and $c_\ell$, add the undirected edge $e := [v(c_{1}),v(c_{2})]$ to $E_{K}$. The capacity $u(e)$ is defined by
    \begin{equation}
    u(e) := \begin{cases}
		w(f) & \text{if } \{v(c_{1}), v(c_{2})\} \cap \{v_{u},v_\ell\} = \emptyset\\
		\infty & \text{else}, \\
		\end{cases}
    \end{equation}
    where $f \in K$ is the common facet of the cells $c_1, c_2$ that exists if neither of them is $c_u$ or $c_\ell$.
\end{enumerate} 
The dual graph construction is visualized in $2$D in Figure~\ref{fig:Dual}.

Let $K^{'}$ denote the complex that results from attaching $c_u$, $c_\ell$, $f_u$, $f_\ell$, and their lower dimensional faces to $K$. Kirsanov \cite{kirsanov2004minimal} essentially establishes that there is a one-to-one correspondence between the valid surfaces in $K'$ and $v_\ell$-$v_{u}$ cuts on the dual graph $G_{K^{'}}$. A $v_\ell$-$v_u$ cut is a partition $V_{K^{'}}=S\cup T$, $S\cap T=\emptyset$ of the vertex set such that $v_\ell \in S$ and $v_u \in T$. Finding a minimum-weight surface is thus equivalent to finding a minimum $v_\ell$-$v_u$ cut, i.e.
\begin{subequations}\label{Opt:sc-mincut}
\begin{alignat}{3}
\min & \text{ } \sum_{e \in \delta(S)} u(e) & \\
\text{subject to: }  & (S,T) \text{ is a } v_\ell\text{-}v_u \text{ cut in } G_{K^{'}}, &
\end{alignat}
\end{subequations}
where $\delta(S)$ denotes the subset of edges with one vertex in~$S$ and one vertex in~$T$.

In order to implement the undirected min $v_\ell$-$v_{u}$ cut, we use the well-known max-flow min-cut duality result (see~\cite{ahuja1993network}) which states that the capacity of a minimum $s$-$t$ cut equals the maximum value of an $s$-$t$ flow.  For computing a maximum $v_\ell$-$v_{u}$ flow, we transform $G_{K'}$ into a directed graph by replacing each undirected edge with a pair of directed edges which are oriented in opposite directions. The capacities of both directed edges are set to the capacity of their undirected counterpart. The maximum $v_\ell$-$v_{u}$ flow is then computed in the directed dual graph using the \textit{push\_relabel\_max\_flow}() function from the Boost graph library~\cite{siek2002boost}. A minimum cut can be computed in linear time from the output of the max flow algorithm using standard techniques \cite{ahuja1993network}. The edges of this cut correspond to the facets of the desired minimum-weight surface. For details about cuts and network flows we refer to~\cite{ahuja1993network}. 

The time complexity of Kirsanov's approach is $\mathcal{O}(N^{3})$, where $N$ denotes the number of $3$-cells in the complex. We implemented Kirsanov's method in C++ using the Boost graph library~\cite{siek2002boost} and proceed to experimentally show its superiority compared to the linear programming approach from Eq.~\eqref{Eq. Definition Min Surface LP}, which is implemented in C++ using the GLPK library.

\begin{figure}[t]
    \centering
    \includegraphics[width=\columnwidth]{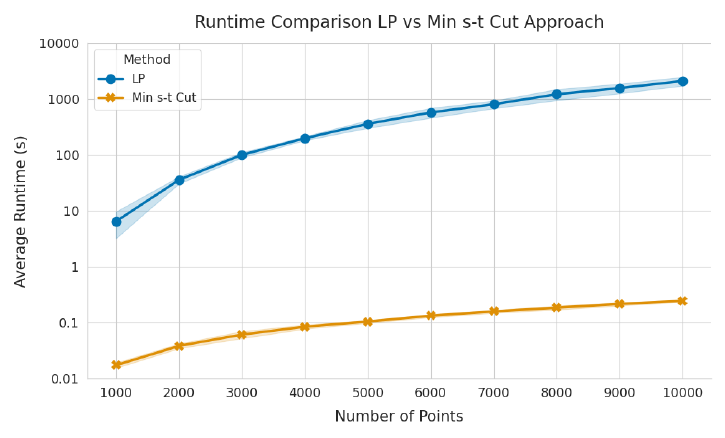}
    \caption{Runtime comparison of the integer linear programming (LP) and minimum $s$-$t$ cut approaches for the computation of minimum-weight surfaces. The Voronoi diagrams are generated from binomial point processes with $1\,000$ to $10\,000$ points  within the unit cube. Running times are reported on a logarithmic scale. The shaded bands show the variability ($\pm 2$ standard deviations) across the runs.}
    \label{fig:runtimes}
\end{figure}

In the following we compare computation times of the original (integer) LP-based algorithm and our new  minimum $s$-$t$ cut approach for solving minimum-weight surface problems on Voronoi diagrams generated from a binomial point process within the unit cube $Q = [0,1]^3$. That is, a fixed number $n$ of points is placed independently and uniformly in $Q$ \cite{chiu_al2013stochasticgeometry}. We chose $n$ from $1\,000$ to $10\,000$ in increments of $1\,000$, and generated $10$ realizations per setting. The mean runtimes of the two methods are shown in Figure~\ref{fig:runtimes}. The observations suggest that both algorithms have a polynomial time complexity. However, the minimum $s$-$t$ cut is already much faster for small instances and scales better with $n$. Between $n=1\,000$ and $n=10\,000$, its running time increases by a factor of approximately $15$, whereas the runtime of the LP approach increases by a factor of $325$. The difference in runtime for $n=1\,000$ is large enough that the minimum $s$-$t$ cut approach remains significantly faster on the largest considered instances ($n=10\,000$, $0.25$\,s) than the LP approach on the smallest ones ($n=1\, 000$, $6.4$\,s). At $n=10\,000$, the mean runtimes are approximately $0.25$\,s and $2\,100$\,s, thus the minimum $s$-$t$ cut approach is about $8\,400$ times faster on these instances. Therefore, we deem the minimum $s$-$t$ cut approach superior in terms of both computational time efficiency and algorithmic scalability, rendering it more suitable for large-scale applications. 

\subsection{Extensions of the algorithm}
\label{Subsection: Extensions of the Algorithm}

So far, we only optimize a single objective function, but in some cases multiple objectives are of interest. Solving such a multicriteria problem means providing compromise solutions forming a ``trade-off'' between the considered objectives. We refer to~\cite{ehrgott:mco} for an introduction to multicriteria optimization. Suppose that instead of a single edge weight function $u\colon E\rightarrow\mathbb{R}_{\geq 0}$, we are given $k\geq 2$ objectives
$u_i\colon E\rightarrow\mathbb{R}_{\geq 0}$, $i=1,\dotsc,k$. For simultaneous minimization of terms of the form $ u_i(\delta(S)):=\sum_{e \in \delta(S)} u_i(e)$, an ordering of vectors of function values must be defined. 

Let $y,y'\in\mathbb{R}^k$.  We write $y\leqq y'$ if $y_i\leq y'_i$ for $i=1,\dotsc,k$
and $y\neq y'$. For an $s$-$t$ cut $(S,T)$ define $F(S):=(u_{1}(\delta(S)),...,u_{k}(\delta(S)))$.  Then, cut $(S,T)$ \emph{dominates} cut~$(S',T')$, if $F(S)\leqq F(S')$, that is, it is at least as good as~$(S',T')$ with respect to all objectives~$u_i$ and strictly better with respect to at least one.  A cut is \emph{efficient} or \emph{Pareto optimal}, if it is not dominated by any other cut. Let us denote by~$X$ the set of all $s$-$t$ cuts in a given graph~$G=(V,E)$ and by $Y := F(X)$ the set of their images. The set of efficient solutions is denoted by~$X_E$ and its image $F(X_E)\subseteq\mathbb{R}^k$ is the so-called Pareto frontier.  

As in the single-criterion case, solving for a minimum-weight surface w.r.t. multiple objectives/edge weights is equivalent to solving a multicriteria minimum $v_\ell$-$v_{u}$-cut in $G_{K'}$. In general, it is difficult to provide the entire Pareto frontier, since it might be of exponential size and the problem is strongly NP-hard even for two objectives~\cite{Boeckmann2026}. Thus, for the scope of this paper we focus on special Pareto optimal solutions, obtained through scalarization and lexicographic optimization.

The idea of scalarization is to define a linear combination
\begin{equation}
    \sum_{i=1}^k \lambda_i u_i(\delta(S))
\end{equation}
of the objectives w.r.t.\ a weight vector $\lambda=(\lambda_1, \ldots, \lambda_k) \in \mathbb{R}^k$ satisfying $\lambda_i > 0$ and $\sum_{i=1}^k \lambda_i=1$ and then solve the resulting single criterion minimum cut problem. An optimal cut $(S^*, T^*)$ of the scalarized problem is clearly Pareto optimal for the multicriteria problem. Otherwise, there would exist a dominating cut, which has a strictly better scalarized objective value, contradicting the optimality of $(S^*, T^*)$~\cite{ehrgott:mco}. Note that weighted sum scalarizations only yield \emph{supported} Pareto optimal cuts, i.e., cuts whose images lie on the boundary of $\text{conv}(Y) + \mathbb{R}^k_{\geq 0}$. Among these, the \emph{extreme supported} nondominated points are the extreme points (vertices) of this set. For two objectives, all extreme supported nondominated points can be enumerated by the dichotomic search method~\cite{DICHOTOMICSEARCH1979, ehrgott:mco}, which solves one scalarized minimum $s$-$t$ cut problem per point found.

For the rest of this section, we focus on lexicographically optimal solutions of the multicriteria problem and how to compute them efficiently. Let $y^{1}, y^{2} \in \mathbb{R}^{k}$. If $y^{1} \neq y^{2}$, let $\pi \in S_{k}$ be a permutation in the $k$th symmetric group and $i^{*} := \min{\{i \mid y^{1}_{\pi(i)} \neq y^{2}_{\pi(i)}\}}$. Then \[y^{1} \leq_{\text{lex}(\pi)} y^{2} :\Leftrightarrow \left( y^1\neq y^2 \text{ and } y^{1}_{\pi(i^{*})} < y^{2}_{\pi(i^{*})}\right) \]
is called the \textit{lexicographic order} with respect to~$\pi$.
Additionally, for $\pi = \text{id}$, we simply write $\leq_{\text{lex}}$.

A solution $x^{*} \in X$ (an image $y^{*} = F(x^{*}) \in Y$) is called a \emph{lexicographically optimal solution (image)} if there is no $y\in Y$ such that 
$y \leq_{\text{lex}(\pi)} y^*$. It is well known that any lexicographically optimal solution is also Pareto optimal~\cite{ehrgott:mco}. 

A lexicographically optimal $s$-$t$ cut can be computed by solving a single objective minimum $s$-$t$ cut problem. Since $X$ is finite, there exist weights $\lambda_1^\pi, \ldots, \lambda_k^\pi > 0$ such that every minimum $s$-$t$ cut with respect to $\sum_{i=1}^{k}{\lambda}_i^\pi u_{\pi(i)}$ is lexicographically optimal with respect to $\leq_{\text{lex}(\pi)}$. For rational data, an explicit choice of such weights is given by the scaling approach of~\cite{SHERALI1982}. See also~\cite{VOLGENANT2002} for a description of this approach and its complexity for general combinatorial optimization problems. For large instances or many objectives, the scaling approach is usually impractical, as the scalarization weights increase rapidly, which may cause numerical difficulties.

However, one can avoid the explicit use of those weights by handling them implicitly using tuples. Since many maximum flow algorithms are of combinatorial structure, i.e., they only use additions, subtractions, and multiplications with constants of input values as well as comparisons of those values~\cite{ahuja1993network,Goldberg+Tarjan:maxflow}, one does not need to explicitly compute the scalarized weight of an edge. Instead of storing $\sum_{i=1}^k \lambda_i^\pi u_{\pi(i)}(e)$ one simply stores the tuple $(u_{\pi(1)}(e),\dotsc,u_{\pi(k)}(e))$.  Addition, subtraction, and multiplication by constants are carried out componentwise, as for vectors, while two $k$-tuples are compared lexicographically. This also works for real-valued weights, and for constant~$k$ a lexicographically optimal solution can be computed in strongly polynomial time. Thus, one can circumvent the explicit computation of large values.

\section{Applications}
\label{sec:applications}

For fixed intensity, the geometric appearance of the minimum-weight surface can be altered by choosing the facet weights $w(f)$ depending on various geometric characteristics of the facets. Setting all facet weights to a constant will result in a surface with a minimal number of facets. Another obvious choice is to set the weights proportional to the facet areas which leads to a surface of minimal area. Alternative choices of the weights might consider the boundary length or the sphericity of the facets such that facets of particular shapes are prioritized in the minimum-weight surface.

In practice, crack growth can also be governed by microstructure features of the material. For instance, darker gray values in the CT image indicate a reduced material density, e.g., due to the presence of air pores. In such regions, the material might be softer and favor the development of a crack. In addition, cracks in concrete often grow along the boundary of inclusions, see Figure~\ref{fig:real-cracks-ours} and \cite{Jung2025}. This motivates the use of image adaptive facet weights. 

\begin{figure}[t]
    \centering
    \includegraphics[width=\columnwidth]{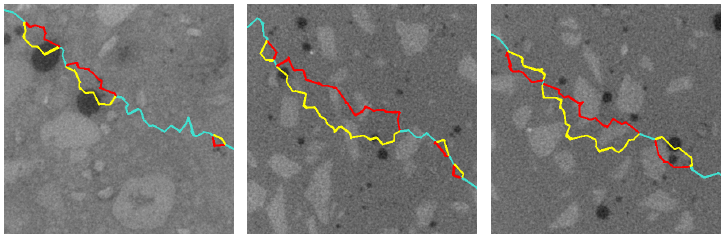}
    \caption{Example of $2$D slices of concrete with crack realizations computed using constant weights (red), gray value weights (yellow), and locations where the two realizations coincide (blue). Gray values are computed on an equalized image.}
    \label{Figure: Examples Grayvalue cracks in concrete images}
\end{figure}

Assume that we are given a discretized label image $\mathcal{J}$ of the Voronoi diagram over the bounding cuboid $Q$, where cell $c_i$ carries label $i$, and a gray value image $\mathcal{I}$ of the same size in which the synthetic crack should be embedded. Every facet $f$ is shared by exactly two cells $c_a$ and $c_b$. The voxels in the discretized cuboid $Q$ which belong to the facet $f$ can be computed by 
\begin{equation}
    V(f) = \{ v \in Q \ \vert \ \exists v' \in N_{26}(v) \ \colon \{ \mathcal{J}(v), \mathcal{J}(v') \} = \{ a,b \} \},
\end{equation}
where $N_{26}$ denotes the $26$-neighborhood of $v$. The weight of the facet is then defined as the mean of the grayscale intensities, i.e.,
\begin{equation}
    \label{Equation: grayscale weights}
    w(f) = \frac{1}{\vert V(f) \vert} \sum_{v \in V(f)} \mathcal{I}(v).
\end{equation}
This definition follows~\cite{Jung2025} where image adaptive facet weights were previously proposed. Since the range of grayscale values in a raw concrete image generally does not vary much, solving the min $s$-$t$ cut problem on the weights directly computed from Eq.~\eqref{Equation: grayscale weights} might change the generated crack only slightly from the crack computed with constant weights. To enhance the contrast and therefore the information conveyed in the facet weights, the grayscale image can be spread to the full range of gray values or a histogram equalization~\cite{gonzales_woods2002imageprocessing} can be applied. Figure~\ref{Figure: Examples Grayvalue cracks in concrete images} shows a comparison of cracks generated with constant weights and grayscale weights computed on an equalized concrete image. In all three examples we clearly observe how the crack computed from grayscale weights (yellow) traverses air pores (dark) and avoids aggregates (bright, due to higher density), whereas the crack computed from constant weights (red) passes through the aggregates.

\begin{figure}[t]
    \centering
    \includegraphics[width=\columnwidth]{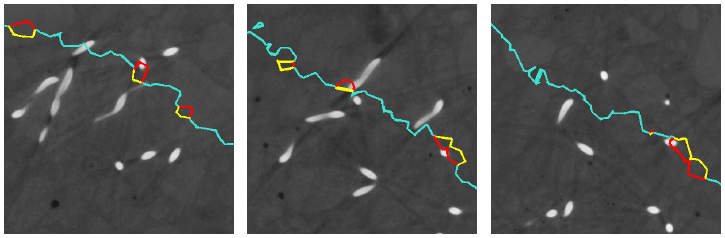}
    \caption{Example of $2$D slices of steel fiber reinforced concrete with crack realizations computed using constant weights (red), gray value weights (yellow), and locations where the two realizations coincide (blue). The gray value weights are computed on a spread image.}
    \label{Figure: Examples Grayvalue cracks in steelfiber images}
\end{figure}

Another possible application for grayscale weights is crack generation in steel fiber reinforced concrete images. Cracks computed with constant facet weights will not correctly represent the interaction between cracks and fibers. We expect that cracks that strike a fiber close to its center will continue to form a straight plane, while cracks that strike the fiber near its end will bypass it. Steel fibers have significantly higher grayscale values than the concrete matrix. Hence, gray value weights should prefer cracks that avoid the steel fibers provided that this does not involve too long a detour. In Figure~\ref{Figure: Examples Grayvalue cracks in steelfiber images}, three examples demonstrate how the crack computed from gray value weights (yellow) avoids multiple steel fibers that the crack computed from constant weights (red) goes through.

\begin{figure}[t]
    \centering
    \includegraphics[width=\columnwidth]{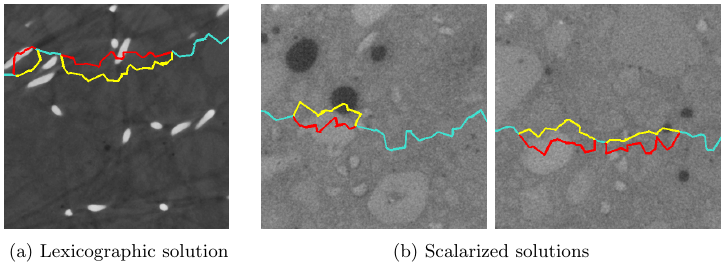}
    \caption{Comparison of solutions obtained by optimizing the number of facets alone and by additionally considering gray value weights in a bicriteria problem. Single criterion (red), lexicographic or scalarized bicriteria (yellow, $\lambda=(0.5,0.5)$), both coincide (blue).}
    \label{Figure: Example Lexicograhic and scalarized bicriteria}
\end{figure}

As shown in Section~\ref{Subsection: Extensions of the Algorithm}, the min $s$-$t$ cut formulation allows for a fast computation of lexicographically optimal solutions of the multicriteria minimum-weight surface problem. In total we consider four different characteristics for the minimum-weight surface: number of facets, area, angles between the normal vectors of the facets and the y-axis (height direction), and the mean gray values of the facets. We tested all combinations on $100$ Voronoi diagrams generated from binomial point processes containing between $1\,000$ and $10\,000$ points. The results show that, when area, angle, or grayscale weights are used as the primary objective, the lexicographically optimal solutions are independent of the chosen secondary objective and coincide with their corresponding single criterion problems. Hence, these results provide strong empirical evidence that the optimal solutions of the single criterion problems are unique.

Choosing the number of facets as the first objective generally does not yield a unique solution, see Figure~\ref{Figure: Example Lexicograhic and scalarized bicriteria}a. In this example, the lexicographically optimal solution of the bicriteria problem (yellow), using grayscale weights as the second objective, avoids two steel fibers.  The crack generated by the single criterion problem minimizing only the number of facets (red), intersects these fibers. However, the number of facets limits the influence the second objective can have on the solution. 

Examples of scalarized solutions of a bicriteria problem with $\lambda = (0.5, 0.5)$ for the number of facets and the gray values are shown in Figure~\ref{Figure: Example Lexicograhic and scalarized bicriteria}b. To prevent one objective from dominating the other due to differences in the magnitude of their facet weights, we scale both objectives such that their maximum facet weights coincide. In both cases, the lexicographically optimal solution (red), which coincides in the slice with the single criterion solution for the number of facets, closely misses some air pores and intersects aggregates. The solution to the scalarized problem (yellow) adapts the crack such that it intersects these air pores and avoids the aggregates. In both cases the number of facets in the optimal scalarized solution increases by only $1\%$ compared to the single criterion problem minimizing the number of facets. In comparison, the optimal solution for the single criterion gray value problem increases the number of facets by $5$--$6\%$.

\begin{figure}[t]
    \centering
    \includegraphics[width=\columnwidth]{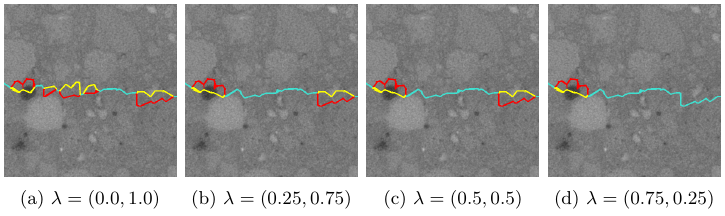}
    \caption{Comparison of single criterion solutions minimizing the number of facets and scalarized bicriteria solutions minimizing number of facets ($\lambda_1$) and gray value weights ($\lambda_2)$ for different $\lambda = (\lambda_1, \lambda_2)$. The single criterion solution is shown in red, scalarized bicriteria solutions in yellow, and both coinciding in blue.}
    \label{Figure: Comparison Scalarized optimal solution with different lambda}
\end{figure}

In Figure~\ref{Figure: Comparison Scalarized optimal solution with different lambda}, we investigate the influence of different choices for $\lambda$ on the generated crack. In particular, we observe a crack that closely misses an air pore when computed from the single criterion problem minimizing the number of facets.  Solving the scalarized bicriteria problem yields solutions differing from both single criterion solutions shown in Figure~\ref{Figure: Comparison Scalarized optimal solution with different lambda}a. This allows one to find a trade-off between the gray value weights and the number of facets. In particular, we observe that a relatively small value of $\lambda_2=0.25$ for the gray value weights already suffices for the crack to hit the air pore (see Figure~\ref{Figure: Comparison Scalarized optimal solution with different lambda}d). Furthermore, changing $\lambda$ does not necessarily change the generated crack. Figure~\ref{Figure: Comparison Scalarized optimal solution with different lambda}b and~\ref{Figure: Comparison Scalarized optimal solution with different lambda}c show the same crack despite different choices of $\lambda$.

\begin{figure}[t]
    \centering
    \includegraphics[width=\columnwidth]{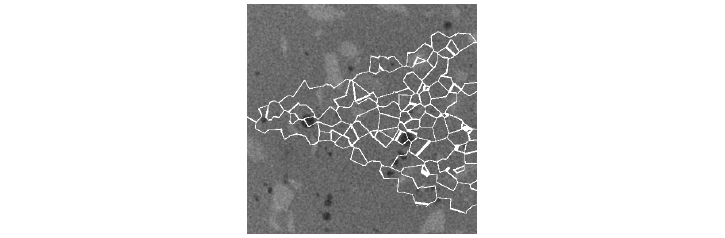}
    \caption{Variation of possible cracks obtained by fixing two of the four vertices on the cube edges and varying the other two.}
    \label{Figure: Changing sources}
\end{figure}

Recalling the minimum-weight surface problem from Eq.~\eqref{Eq. Definition Min Surface LP}, the optimization problem depends on a closed boundary cycle $P$ that is fixed in advance. This constraint limits the range of admissible crack structures. Comparing generated cracks across different boundary cycles $P_1, \ldots, P_n$, $n \in \mathbb{N}$ can provide valuable insights and enables the selection of more realistic synthetic cracks. However, each boundary cycle $P_i$ requires to fully solve the minimum-weight surface problem. Although these problems can be solved completely independently and can be easily parallelized, the LP approach becomes impractical for large $n$ due to its high computational cost. The huge computational advantage of our new method makes such a comparison feasible. 

A practical application of this approach is in bending tests. In such tests, the starting location of the crack on one face can be reliably predicted, while the crack path through the concrete and its exit location on the opposite face depend on the material. However, fixing the boundary cycle $P$ constrains the entry and exit points, thereby limiting the admissible crack paths. A more flexible approach is to fix the starting vertices on one face and compute the minimum-weight surfaces for all possible combinations of exit vertices on the opposite side of the cube. This strategy enables a diverse range of crack structures, as illustrated in Figure~\ref{Figure: Changing sources}. From this set, we can extract a candidate subset using some selection criteria, e.g.\ the solutions that are Pareto optimal in this set w.r.t.\ a set of objectives. The resulting candidate set can then be evaluated by a domain expert who selects the physically most realistic crack.

\section{Discussion and outlook}
\label{sec:usefulness-semi-synthetic}

Minimum-weight surfaces of Voronoi diagrams based on random point processes are a versatile means to generate crack structures adaptable to real cracks. They can reproduce the shapes, the thickness ranges, the roughness, and the branching of real cracks while being controlled by a small number of parameters, only. 
Semi-synthetic images derived from these synthetic cracks and real CT images of concrete are the only way to train ML models for semantic segmentation of cracks in CT images of concrete. 

The usefulness of semi-synthetic 3D crack images in research has been proven several times: They enable the quantitative comparison of segmentation methods \cite{barisin22}. A surprising finding in \cite{barisin22} was that Hessian based percolation was the winning classical method, better than subjectively judged by its own inventors \cite{paetsch12}. 

State-of-the-art ML models \cite{barisin22,nowacka24,ict24} and completely new ones \cite{barisin22riesz,itwm-ml-book} were successfully trained on them. 
They segment real cracks in real CT images of real concrete, too,
\cite{ict22,ndt-ce,ict23}, even with reinforcing fibers 
\cite{itwm-ml-book,nowacka24,ict24}. 

\begin{figure}[t]
	\centering
    \includegraphics[width=\columnwidth]{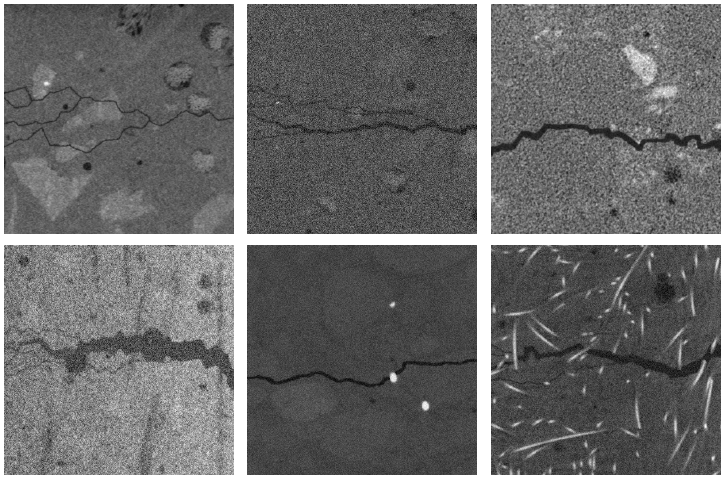}
	\caption{2D slices of 3D synthetic crack structures embedded into 3D images of various concrete types generated by CT.}\label{fig:selection-vorocrack3d}
\end{figure}

The flexibility of the crack model and the fact that it is controlled by just a few parameters, enable adaptation to new experimental setups, new types of crack structures, and -- in combination with CT images of uncracked samples -- to new materials. Figure~\ref{fig:selection-vorocrack3d} gives a visual impression of this versatility. 

VoroCrack3D \cite{vorocrack3d} is a selection of the semi-synthetic crack images open for further research purposes.
However, generalization, e.g., to the polymer fiber reinforced concrete as shown in the bottom row of Figure~\ref{fig:real-cracks-ours}, often requires new training or at least fine-tuning \cite{nowacka24}. 
The fast algorithm presented here now allows generating new training data ``on the fly'' if needed. In the future, civil engineers could train or fine-tune pre-trained models using semi-synthetic training data they create themselves. To this end, they could combine cracks produced by a dedicated structure generator and images of the concrete they plan to investigate. Our multicriteria approach can then serve as a decision support to select suitable crack candidates. 

\section*{Declarations}

\subsection*{Availability of data and materials}
Semi-synthetic crack data is available in the dataset VoroCrack3D~\cite{vorocrack3d}.

\subsection*{Funding}
Support by the German Federal Ministry of Research, Technology and Space (BMFTR) through project AutoCrack3d (03VP14061) is gratefully acknowledged. Andrei Rotaru was funded by the Deutsche Forschungsgemeinschaft (DFG, German Research Foundation) -- GRK 2982, 516090167 ``Mathematics of Interdisciplinary Multiobjective Optimization''.

\bibliography{litbank,main}

\end{document}